\documentclass[10pt,twocolumn,letterpaper]{article}
\usepackage[pagenumbers]{cvpr}
\ifdefined\pdfsuppressptexinfo\pdfsuppressptexinfo=-1\fi
\newtheorem{theorem}{Theorem}

\definecolor{cvprblue}{rgb}{0.21,0.49,0.74}
\usepackage{atbegshi}
\usepackage[pagebackref,breaklinks,colorlinks,allcolors=cvprblue]{hyperref}
\title{Certified Evidence Reuse for 3D Scene Memory Under SLAM Pose Revisions}
\author{Mohamed Gallai \quad Azaz-Ur-Rehman Nasir \quad Anwar Elhadad\\
Binghamton University\\
{\tt\small \{mgallai, anasir5, aelhada1\}@binghamton.edu}}
\begin{document}
\twocolumn[{
\renewcommand\twocolumn[1][]{#1}
\maketitle
\begin{minipage}{\textwidth}
\captionsetup{type=figure}
\centering
\includegraphics[width=\textwidth]{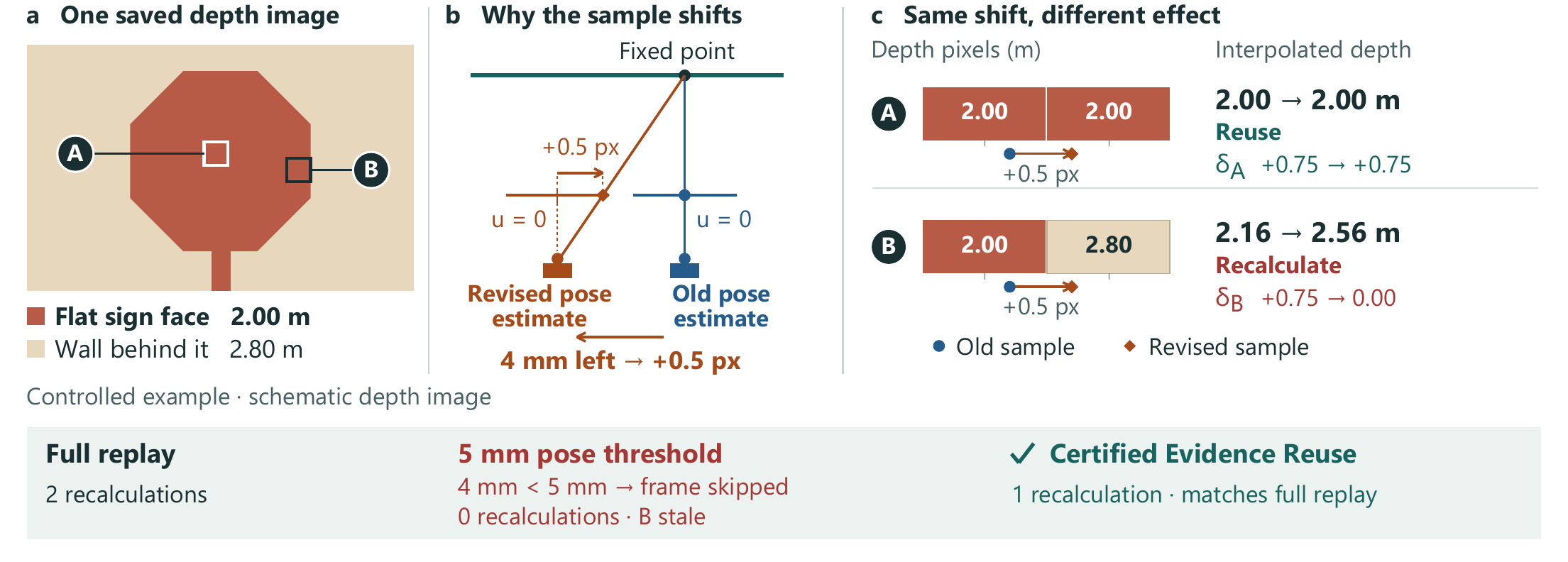}
\caption{\textbf{Same pose revision, different local evidence.} (a) Two regions lie on a 2.00 m sign against a 2.80 m wall. (b) Revising the saved frame's pose 4 mm left shifts projections 0.5 px right at $f=250$ px, relative to each local image origin. (c) The multiscale soft contribution $\delta_A$ is unchanged, while $\delta_B$ changes from $+0.75$ to zero. At B, radius-4 weighting gives a 0.04 m residual initially and 0.14 m after revision, beyond the 0.128 m support cutoff (Supplement S7.4). Certification reuses A and recalculates B. Geometry is schematic and the counts denote exact evidence evaluations, not trajectory runtime.}
\label{fig:invention}
\end{minipage}

\par\vspace{\textfloatsep}
}]
\begin{abstract}
SLAM pose revisions can change what a saved depth observation says about a surface's presence. Because clipped log-odds accumulation is non-invertible, correcting an earlier update cannot generally be reduced to subtracting it from the final score. Full replay restores consistency but repeats comparisons whose contributions may remain unchanged. Frame-wide motion thresholds skip work, yet the same revision can leave evidence unchanged on a smooth surface and alter it at a depth boundary. We introduce Certified Evidence Reuse, which certifies unchanged region-keyframe contributions and recomputes the remainder before replaying the clipped histories. For fixed surface geometry, eight-corner projective bounds and lazily populated multiradius depth summaries test local invariance. Certification is conditional on conservative numerical enclosures of the implemented scorer, with recalculation when its conditions fail. Across 50,000 adversarial trials, all 42,823 skipped contributions matched full replay exactly. Native RTAB-Map evaluations on TUM RGB-D and sensor-adapted ETH3D also recorded zero contribution differences. On ten dense TUM configurations with neighborhood scoring, certification reduces aggregate memory-maintenance time by 42.17\% against optimized full replay and 36.22\% against the fastest of three exact baselines selected per configuration, winning six of ten against the latter. In aggregate across these ten dense TUM configurations, it outperforms all four tested 1~mm accumulated-motion settings in runtime and replay fidelity. Across four sensor-adapted ETH3D neighborhood-scoring suites, aggregate speedups over hindsight range from $1.250$ to $1.470\times$, with 15 of 16 wins. On two held-out dense recordings, a development-selected threshold matches certification's false and missed removal counts despite score and subpatch-class disagreements. Local depth-evidence certification reduces dense-map replay cost while preserving full-replay outputs, separately from physical-change accuracy.
\end{abstract}

\section{Introduction}
\label{sec:introduction}

A loop closure can change how a robot interprets an old depth image even though the image itself has not changed. Revised camera poses can invalidate earlier comparisons between remembered surfaces and saved depth measurements. Existing reconstruction systems accommodate pose revisions through surface reintegration~\cite{dai2017bundlefusion}, submap pose optimization~\cite{kahler2016real}, and learned de-integration~\cite{stier2023livepose}. We repair the observation history used to track surface presence while avoiding depth comparisons whose contributions remain unchanged.

Our memory bounds confidence through clipped log-odds accumulation, following the motivation for clamping in probabilistic occupancy mapping~\cite{hornung2013octomap}; related spatio-temporal maps also check presence and absence against saved depth~\cite{schmid2022panoptic,schmid2024khronos}. For region $r$, $\delta_{r,t}(T_t)$ is the contribution obtained by comparing its surface samples with depth keyframe $t$ at pose $T_t$. The presence score evolves as
\begin{equation}
L_{r,t}=\operatorname{clip}\!\left(L_{r,t-1}+\delta_{r,t}(T_t),-L_{\max},L_{\max}\right).
\label{eq:clipped_log_odds}
\end{equation}
Clipping permits a confident estimate to respond to contradictory evidence but discards earlier information. Subtracting an old contribution and adding its replacement cannot generally reproduce chronological accumulation. Full replay restores it but repeats surface projections whose contributions remain unchanged.

A frame-wide motion threshold reduces this work by reprocessing only keyframes whose accumulated pose change exceeds a cutoff. Yet identical pose changes can have different effects within one image. In Figure~\ref{fig:invention}, a 4 mm correction leaves the contribution from a smooth patch unchanged but changes that of a patch at a depth boundary. Skipping the frame misses this change, while reprocessing it repeats both comparisons. Safe reuse therefore depends on local depth structure as well as camera motion.

We introduce Certified Evidence Reuse to test invariance per region-keyframe pair. Our main efficiency target is neighborhood scoring, whose saturated gates permit exact reuse even when projections move. Nearest-pixel scoring tests the lower-cost regime. For fixed surface geometry, eight-corner oriented bounding box (OBB) bounds constrain projective displacement, and lazily populated depth summaries test local stability. Once the required summaries are cached, successful certification avoids projecting all $M_r$ samples of a region. Uncertified contributions are recomputed, and all contributions are accumulated with the original chronological clipping rule. Our contributions are:
\begin{enumerate}
\item \textbf{Sufficient conditions for evidence reuse.} Four certificate stages establish invariance under stated numerical-enclosure assumptions. All 42,823 reused contributions in 50,000 adversarial trials matched full replay exactly, as did 16,729,036 native region-keyframe comparisons. Targeted regressions and a 153,831-point cross-frame audit test boundary behavior and geometry.
\item \textbf{Complete-lifecycle evaluation.} Dense TUM certification takes 81.52 seconds versus 140.96 for optimized full replay and 127.81 for the hindsight exact baseline. Across dense TUM, it also beats four 1 mm thresholds in aggregate runtime and replay fidelity. Across four adapted ETH3D soft suites, it wins 15/16 comparisons at $1.250$--$1.470\times$ aggregate speedup over hindsight.
\item \textbf{Empirical operating regimes.} Neighborhood scoring benefits in aggregate, whereas base-map nearest-pixel scoring loses all ten hindsight comparisons. Held-out thresholds match removal counts despite score and class differences. We report memory, construction costs and losing regimes.
\end{enumerate}

\section{Related Work}
\label{sec:related_work}

\noindent\textbf{Online Reconstruction and Pose Revisions.}
Dense mapping includes volumetric fusion~\cite{newcombe2011kinectfusion}, learned fusion and implicit representations~\cite{sun2021neuralrecon,zhu2022niceslam}, and Gaussian maps~\cite{keetha2024splatam,matsuki2024gaussian}.
Pose revisions already have several established treatments. ElasticFusion~\cite{whelan2015elasticfusion} deforms surfel geometry, while K{\"a}hler et al.~\cite{kahler2016real} and Voxgraph~\cite{reijgwart2019voxgraph} optimize rigid submaps. BAD SLAM~\cite{schops2019bad} jointly optimizes keyframe poses and surfels. BundleFusion~\cite{dai2017bundlefusion} de-integrates and reintegrates frames, prioritizing their pose changes. GO-SLAM~\cite{zhang2023goslam} updates an implicit map with globally optimized poses. Loopy-SLAM~\cite{liso2024loopy} and LoopSplat~\cite{zhu2025loopsplat} correct point-based and Gaussian submaps, and Splat-SLAM~\cite{sandstrom2025splatslam} maintains a globally optimized Gaussian map. LivePose~\cite{stier2023livepose} uses learned nonlinear de-integration for dynamic camera poses. These works establish efficient map correction. Our target is the numerical contribution of each saved depth view to a fixed surface's clipped presence history. Frame-level pose-change priorities cannot distinguish smooth surfaces from depth boundaries within the same image, motivating certification at region-keyframe granularity.

\noindent\textbf{Dynamic Scenes and Presence Memory.}
DynamicFusion~\cite{newcombe2015dynamicfusion} reconstructs nonrigid motion, Co-Fusion~\cite{runz2017cofusion} tracks and reconstructs independently moving objects, and DynaSLAM~\cite{bescos2018dynaslam} detects dynamics to recover static background. OctoMap~\cite{hornung2013octomap} maintains bounded log-odds occupancy. Panoptic Multi-TSDFs~\cite{schmid2022panoptic} represents changing scenes with object-level submaps, Dynablox~\cite{schmid2023dynablox} detects motion using high-confidence free space, and ReFusion~\cite{palazzolo2019refusion} filters dynamics using residuals. Langer et al.~\cite{langer2020robust} combine semantic proposals with geometric change verification. Khronos~\cite{schmid2024khronos} integrates motion and long-term change in a spatio-temporal map with ray-based presence checks. We reduce repeated depth evaluation under revised poses while preserving a specified scoring rule. Replay fidelity and physical change classification remain separate evaluation targets.

\begingroup
\clubpenalties 3 10000 10000 0
\noindent\textbf{Geometric Certificates and Conservative Filtering.}
Bounding-volume hierarchies~\cite{gottschalk1996obbtree} and hierarchical depth buffers~\cite{greene1993hierarchical} reject geometric work through spatial bounds. Kinetic data structures~\cite{basch1999data} retain results while certificates remain valid, and robust geometric predicates~\cite{shewchuk1997adaptive} use numerical error bounds to distinguish safe evaluations from those requiring further work. We share this conservative-filtering principle, but certify a stored depth contribution after discrete pose revisions. Eight-corner projective bounds and lazy multiradius depth summaries establish sufficient conditions for reuse. Outside these conditions, the original scorer recalculates the contribution. Our conditional guarantee requires conservative numerical enclosures, and timing includes summary construction and lazy population.
\par\endgroup

\section{Problem Formulation and Observation Model}
\label{sec:problem_formulation}

\subsection{Clipped Surface-Presence Memory}
We represent the scene as a set $\mathcal R$ of $N$ regions, each with $M_r$ fixed world-space samples $P_r$. Each saved keyframe provides depth $D_t$, intrinsics $K_t$, and a camera-to-world pose $T_t=(R_t,c_t)$. SLAM revises poses while region geometry, depths, intrinsics and scoring parameters remain fixed. For $p_{r,i}\in P_r$,
\begin{equation}
\begin{aligned}
(x_i,y_i,z_i)^\top&=R_t^\top(p_{r,i}-c_t),\\
(u_i,v_i)&=(f_xx_i/z_i+c_x,f_yy_i/z_i+c_y).
\end{aligned}
\label{eq:camera_coordinates}
\end{equation}
The observation operator $F_m$ compares these projections with saved depth and returns one contribution per region-keyframe pair,
\begin{equation}
\delta_{r,t}(T_t)=F_m(P_r,D_t,K_t,T_t).
\label{eq:evidence_operator}
\end{equation}
Positive contributions support presence at the remembered location, negative contributions weaken it, and zero leaves the score unchanged. They do not establish object identity.

We accumulate contributions chronologically using Eq.~\eqref{eq:clipped_log_odds}, with $L_{r,0}=2$ and $L_{\max}=4$. A region is present for $L\geq1.5$, absent for $L\leq-1.5$, and uncertain otherwise. This bounded log-odds score favors change responsiveness rather than a calibrated posterior. Repair must preserve the order of addition and clipping.

\subsection{Two Fixed Observation Operators}
\noindent\textbf{Hard lookup (hard).} Project samples with camera depth in $[0.2,6.0]$ m and continuous coordinates inside the image. Round with $\lfloor u+0.5\rfloor$, $\lfloor v+0.5\rfloor$, retaining the nearest predicted depth at each duplicated pixel. With $\tau(z)=0.02\,\mathrm m+0.01z$, valid measured depth $d$ gives support for $|d-z|\leq\tau$, free space for $d>z+\tau$, and occlusion for $d<z-\tau$. Invalid depth is unknown. The fixed gates in Supplement S1 convert support/free-space fractions into $\delta_{\mathrm{hard}}$ while counting occluded and unknown pixels in the denominator. When all retained pixels share an informative label, the contribution is $+0.75$ or $-0.75$ if the gates pass. Deduplication couples samples through their shared pixels.

\noindent\textbf{Neighborhood scoring (soft).} Our operator retains all samples, combining validity-normalized bilinear depth with radius-$1,2,4$ depth envelopes to tolerate local depth variation. Nine features describe coverage, support, free space and occlusion, with border and edge weights moderating uncertain comparisons. Supplement S1 specifies every feature, missing-data branch and gate. Using the cubic ramp $h(q)=q^2(3-2q)$ on $q=\operatorname{clip}((x-\alpha)/(\beta-\alpha),0,1)$, these gates produce
\begin{equation}
\delta_{\mathrm{soft}}
=0.75\gamma_{\mathrm{sup}}-\gamma_{\mathrm{abs}}-0.05\gamma_{\mathrm{shift}}.
\label{eq:soft_delta}
\end{equation}
The shift gate penalizes disagreement between narrow and broad support. All baselines share these operators. Cubic ramps have exact saturated values, although validity branches remain discrete. Triples $(\gamma_{\mathrm{sup}},\gamma_{\mathrm{abs}},\gamma_{\mathrm{shift}})$ of $(1,0,0)$, $(0,1,0)$ and $(0,0,0)$ give exact contributions $+0.75$, $-1$ and $0$. Preserving such a plateau, including a zero shift penalty, allows exact reuse even when interpolated depths change.

\subsection{Strong Per-Contribution Soundness}
After a pose revision to $T_t'$, a strongly sound repair returns
\begin{equation}
\widehat\delta_{r,t}(T_t')=\delta^{\mathrm{full}}_{r,t}(T_t')
\label{eq:soundness}
\end{equation}
for every pair. This means exact numerical equality to the specified full-replay implementation, not merely matching final classes. Pose equality is unnecessary if contribution invariance can be established. Otherwise, repair recalculates the contribution. We evaluate physical scene change separately.

\section{Certified Evidence Reuse}
\label{sec:method}

\begin{figure*}[t]
\centering
\includegraphics[width=\textwidth]{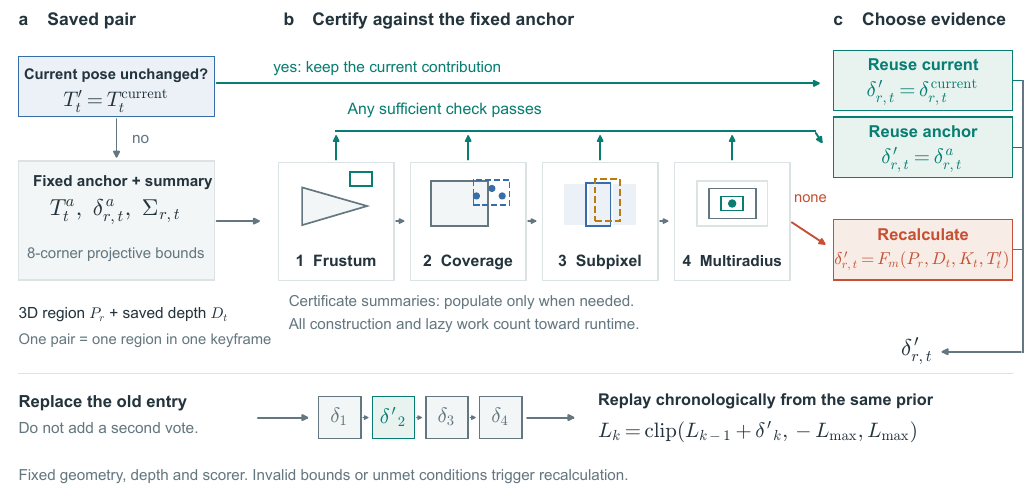}
\caption{\textbf{Certified evidence reuse after a pose revision.} An unchanged current pose reuses its current contribution. Otherwise, sufficient checks permit anchor reuse or fall back to the original scorer. Summaries are populated lazily, with all construction and selection charged to repair. The selected value replaces the old entry before clipped chronological accumulation. Failure to certify does not imply changed evidence.}
\label{fig:certified_repair}
\end{figure*}

Each region-keyframe pair fixes its first-evaluation anchor pose $T_t^a$, contribution $\delta_{r,t}(T_t^a)$ and summary $\Sigma_{r,t}$. An unchanged current pose reuses the current contribution. Otherwise, four sufficient tests compare $T_t'$ with the anchor (Fig.~\ref{fig:certified_repair}). Passing reuses the anchor contribution, which may differ from the current value. Failure invokes $F_m$ without establishing that the contribution changed. Replaced entries are accumulated chronologically from the original prior with clipping.

\begin{samepage}
\begin{theorem}[Conditional soundness of evidence reuse]
\label{thm:reuse}
Fix the region samples, depths, intrinsics and deterministic scorer. Assume exact cached contributions and conservative bounds in that scorer's arithmetic. Reusing current entries at identical poses or anchor entries satisfying Stages~1--4, and evaluating all remaining changed pairs, reproduces every full-replay contribution, score and class.
\end{theorem}
\noindent\textit{Proof sketch.}
Exclusion and low coverage preserve zero contributions. Stability tests preserve hard fractions and gates or the same exact plateau. Each reused or evaluated entry therefore equals full replay. Induction from the common prior through Eq.~\eqref{eq:clipped_log_odds} gives equal scores and classes. Supplement S2 proves accumulation equivalence, S3--S4 establish the stage conditions, and S5 states their numerical scope.
\end{samepage}

\subsection{Eight-Corner Geometry and Coverage}
A PCA-aligned box with vertices $V_r$ encloses $P_r\subset\operatorname{conv}(V_r)$. \textbf{Stage 1} certifies zero when the revised box lies strictly outside one common frustum half-space and the anchor is also known to contribute zero. Image support and depth limits are mode-specific.

For remaining pairs, changes in camera coordinates satisfy
\begin{equation}
\Delta u(x)=
\frac{f_x\Delta X(x)-(u_a(x)-c_x)\Delta Z(x)}{Z'(x)},
\label{eq:proj_shift}
\end{equation}
with the analogous identity for $v$. When $Z'>0$ throughout the box, fixing $u_a$ makes this ratio linear-fractional in $x$, so its extrema occur at vertices. Affinity in $u_a$ then permits testing the two endpoints of its cached interval. These tests use eight corners instead of $M_r$ samples to bound directional image shifts and establish $|\Delta Z|\leq B_z$. Independent intervals can loosen the bound. Sign-aware interval division handles cases requiring a separate positive-depth enclosure.

\textbf{Stage 2} handles insufficient coverage. With anchor count $n_{\mathrm{proj}}$ below $n_{\min}=\lceil q_mM_r\rceil$, where $q_{\mathrm{hard}}=0.50$ and $q_{\mathrm{soft}}=0.24$, at least $n_{\min}-n_{\mathrm{proj}}$ additional samples must enter. Their ordered entry distances bound the displacement needed for an update. If too few can enter and depth-validity membership remains fixed, a cached zero stays zero.

\subsection{Local Depth Stability}
\textbf{Stage 3} protects hard rounded pixels, viewing-volume membership, nearest-depth winners and comparison labels using signed image and depth margins. This preserves the scoring fractions. An additional one-pixel branch permits isolated samples with continuous anchor $L_\infty$ separation at least $1.20$ pixels and differential $L_\infty$ displacement spread below $0.20$ pixels, provided local depth envelopes preserve their labels. Soft bilinear sampling instead requires plateau certification even when the rounded pixel is unchanged.

\textbf{Stage 4} uses shared depth summaries at shift radii $\ell\in\{1,2,4,8,16\}$. In hard mode, anchor pixels with $L_\infty$ separation at least $2\ell+1$ remain distinct after shifts bounded by $\ell$ in $L_\infty$. Combined with uniform-label and coverage conditions, this preserves an informative plateau despite deduplication. In soft mode, bilinear corners require radius $\ell+1$ around the rounded anchor, and radius-$k$ scoring neighborhoods require $\ell+1+k$.

Each summary stores image allowances $\eta_u^{(\ell)},\eta_v^{(\ell)}$, depth-validity allowance $\eta_z^{(\ell)}$, and invariance margin $m_z^{(\ell)}$. Given conservative absolute displacement bounds $B_u,B_v,B_z$, a radius certifies reuse only when the domain and validity checks pass, $m_z^{(\ell)}>0$, and
\begin{equation}
\begin{aligned}
B_u&<\eta_u^{(\ell)},\qquad B_v<\eta_v^{(\ell)},\\
B_z&<\min\bigl(\eta_z^{(\ell)},m_z^{(\ell)}\bigr).
\end{aligned}
\label{eq:stage4}
\end{equation}
Image allowances include fractional-pixel slack. For soft scoring, depth residual bounds give lower inputs $\underline q_i$ to the monotone cubic: $h'(q)=6q(1-q)\geq0$ on $[0,1]$, hence $h(\underline q_i)\leq h(q_i)$. This bounds each ray feature despite changing sampled depths. Border and edge bounds supply $\underline w_i$.

For anchor samples $i\in A$, let $0\leq\underline a_i\leq a_i'\leq1$ and $0\leq\underline w_i\leq w_i'\leq1$. At most $n_e$ additional samples enter, each with feature and weight in $[0,1]$. For $\theta\in[0,1]$, a sufficient real-arithmetic condition is
\begin{equation}
\sum_{i\in A}\min\{\underline w_i(\underline a_i-\theta),\underline a_i-\theta\}
\geq\theta n_e.
\label{eq:weighted_gate}
\end{equation}
Each term lower-bounds $w_i'(a_i'-\theta)$, while each entrant contributes at least $-\theta$. Thus the weighted mean is at least $\theta$ when the weight sum reaches the scorer's $10^{-9}$ denominator floor. Smaller sums require bounds including that floor. Departures permit $\underline w_i=0$. Upper bounds follow analogously. Certification must fix all three output gates, including the shift penalty, and the cached contribution must equal the resulting $+0.75$, $-1$ or $0$ plateau exactly. Continuous border bounds include $\ell+1$ slack, and edge-weight bounds cover the largest stored depth excursion. Supplement S4 gives the full gate argument.

\subsection{Lazy Evaluation and Numerical Scope}
Initial evidence extraction supplies the anchor data. During repair, pose-equality and box tests precede demand-driven population of missing subpixel and multiradius margins. Population may inspect all $M_r$ anchor samples. Once cached, successful checks use eight-corner geometry rather than full reprojection. A fixed 16-value depth ladder and four binary-search steps construct soft margins. Its edge-weight bound covers $\operatorname{float64}(\operatorname{float32}(0.30))$ m and cached-depth uncertainty. The fixed-anchor policy avoids rebuilding certificates after each revision. Timings include initialization, lazy population, selection, fallback evaluation and chronological accumulation.

Geometry uses binary64 with outward-expanded binary32 depth envelopes. Guards restrict camera depth to $[0.05,60]$ m, camera-coordinate and translation components to magnitude 100 m, and image dimensions and focal lengths to 4096 px (complete predicate in Supplement S5). Geometry margins are $10^{-6}$ m and $10^{-6}$ px, and soft depth margins include $10^{-5}$ m. Failed domain checks cause recalculation. These safeguards address identified rounding mechanisms, but a complete error analysis of all NumPy projection, interpolation and reduction paths is not established. Theorem~\ref{thm:reuse} therefore assumes valid enclosures in the scorer's arithmetic. We separately measure exact numerical agreement with the deterministic implementation in Section~\ref{sec:fidelity_eval}.

\section{Experimental Evaluation}
\label{sec:experiments}

We test replay fidelity, computational cost and physical-change outcomes using saved RTAB-Map~\cite{labbe2019rtabmap} histories from ten TUM~\cite{sturm2012benchmark} trajectory configurations and four ETH3D~\cite{schops2019bad} recordings. These are configurations, not ten independent scenes: two are planar starts and two are odometry settings on the same sitting recording. Every repair method receives identical observations, regions and scoring parameters. Bonn~\cite{palazzolo2019refusion} adds screening but no eligible repairs. Sensor-adapted ETH3D uses a lower odometry inlier threshold, denser feature extraction and automatic resets, entering repair as fixed pose inputs despite drift. The Supplement documents settings, tracking failures, reference coverage and provenance.

\begin{table*}[!t]
\centering
\caption{\textbf{Lifecycle cost across all eleven suites.} Seconds sum five-repeat event/component medians. Best selects the fastest exact baseline per configuration in hindsight. Wins compare certification with Full and Best using unrounded times. Suites reuse recordings under different settings. Per-configuration results are in Supplement S8.1.}
\label{tab:dense_tum}
\small
\setlength{\tabcolsep}{5pt}
\begin{tabular}{@{}lrrrrc@{}}
\toprule
Suite & Configurations & Full replay (s) & Best exact (s) & Certified (s) & Wins Full / Best\\
\midrule
TUM soft ($g=1$) & 10 & 36.632 & 32.473 & 26.251 & 5/10, 4/10 \\
TUM soft ($g=2$) & 10 & 67.255 & 59.382 & 44.353 & 6/10, 5/10 \\
TUM soft ($g=4$) & 10 & 140.961 & 127.809 & 81.519 & 8/10, 6/10 \\
TUM hard ($g=1$) & 10 & 39.138 & 34.571 & 43.841 & 2/10, 0/10 \\
TUM room soft & 10 & 65.331 & 58.192 & 47.120 & 8/10, 7/10 \\
TUM room hard & 10 & 105.021 & 93.772 & 90.884 & 4/10, 4/10 \\
ETH3D adapted soft ($g=1$) & 4 & 8.204 & 7.282 & 5.825 & 4/4, 3/4 \\
ETH3D adapted soft ($g=2$) & 4 & 21.012 & 18.339 & 12.473 & 4/4, 4/4 \\
ETH3D adapted soft ($g=4$) & 4 & 27.164 & 24.302 & 18.711 & 4/4, 4/4 \\
ETH3D adapted hard ($g=1$) & 4 & 17.743 & 13.351 & 10.449 & 3/4, 1/4 \\
ETH3D adapted room soft & 4 & 25.634 & 21.928 & 17.425 & 4/4, 4/4 \\
\bottomrule
\end{tabular}
\end{table*}

\begin{figure*}[!t]
\centering
\includegraphics[width=\textwidth]{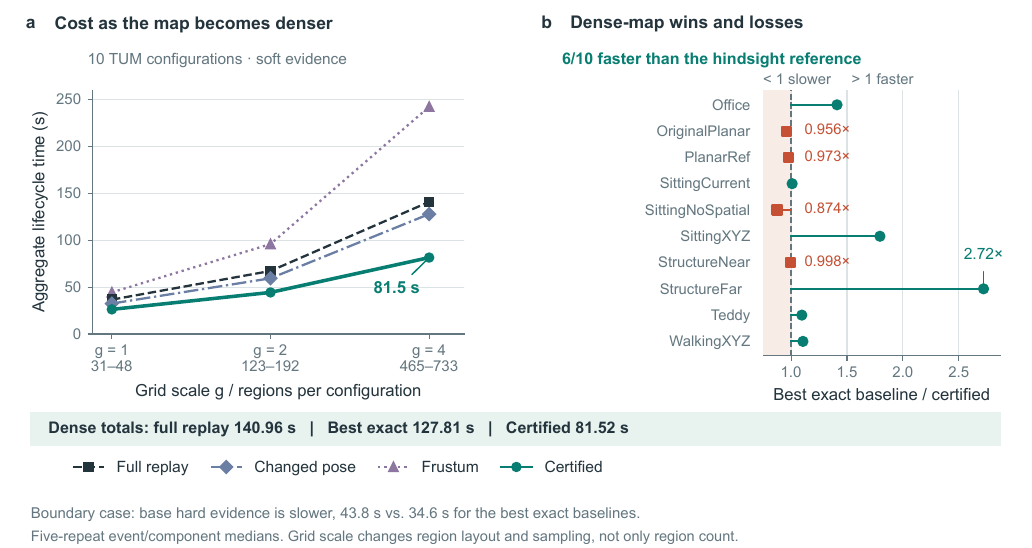}
\caption{\textbf{Lifecycle cost and granularity.} Ten TUM soft-scoring configurations are evaluated at each grid scale. The dense comparison exposes all four losses against hindsight. Ratios below one indicate slower certification. Times include initialization and lazy work.}
\label{fig:complete_lifecycle}
\end{figure*}

\begin{figure*}[!t]
\centering
\includegraphics[width=\textwidth]{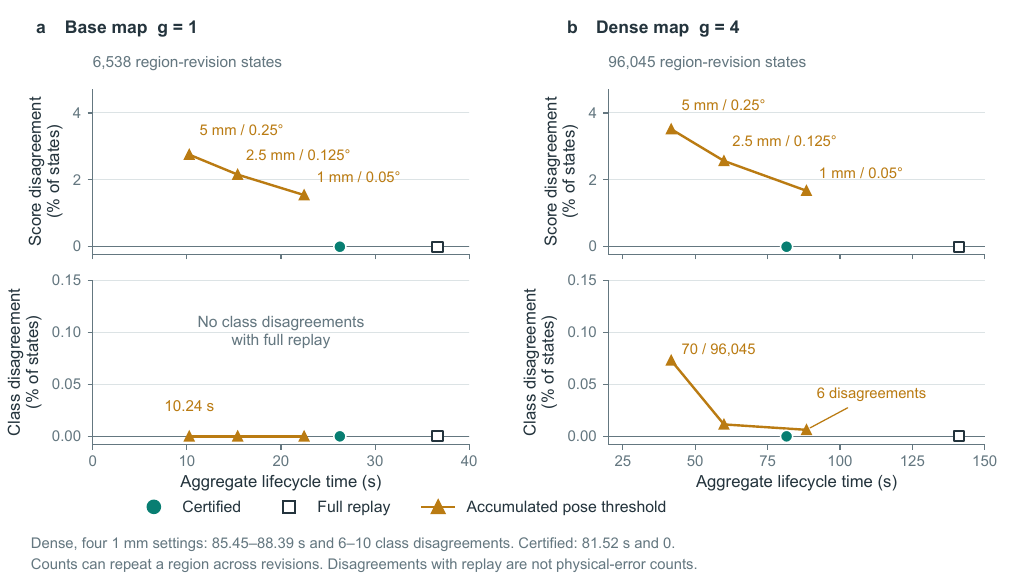}
\caption{\textbf{Runtime versus replay fidelity.} Coupled translation/rotation thresholds trade computation for replay discrepancies. Score disagreements use absolute tolerance $10^{-9}$ and zero relative tolerance. Class rates pool 6,538 base and 96,045 dense region-revision states. The footer separately summarizes four rotation settings at 1 mm.}
\label{fig:runtime_fidelity}
\end{figure*}

\begin{table*}[!t]
\centering
\caption{\textbf{Physical outcomes versus replay fidelity.} WalkingXYZ uses manual parent labels and ETH3D desk reference-depth proxies. False/missed removals use these labels. Score differences and subpatch class counts compare with full replay. Accumulated counts sum over revisions and may count subpatches repeatedly. The selected threshold is $2.5\text{ mm}/0.125^\circ$. Timings are descriptive: fixed method order and unequal shared-initialization costs prevent a reliable speed ranking. Five repeats on WalkingXYZ and three on ETH3D exclude offline parent pooling.}
\label{tab:physical}
\small
\setlength{\tabcolsep}{4pt}
\begin{tabular}{@{}llrccrc@{}}
\toprule
\multicolumn{3}{c}{} & \multicolumn{2}{c}{Parent-region outcomes} & \multicolumn{2}{c}{Disagreement with full replay}\\
\cmidrule(lr){4-5}\cmidrule(l){6-7}
Recording & Method & \shortstack{Lifecycle\\(s)} & \shortstack{False / missed\\removals} & \shortstack{Uncertain\\parents} & \shortstack{Max. final\\parent-score difference} & \shortstack{Subpatch class disagreements\\final / accumulated}\\
\midrule
WalkingXYZ & Full replay & 4.745 & 4 / 0 & 5 & 0 & 0 / 0 \\
WalkingXYZ & Certified & 4.505 & 4 / 0 & 5 & 0 & 0 / 0 \\
WalkingXYZ & Selected threshold & 4.975 & 4 / 0 & 4 & 0.033 & 0 / 3 \\
WalkingXYZ & No repair & 0.976 & 5 / 1 & 5 & 2.196 & 32 / 508 \\
\midrule
ETH3D desk & Full replay & 5.185 & 7 / 8 & 8 & 0 & 0 / 0 \\
ETH3D desk & Certified & 3.716 & 7 / 8 & 8 & 0 & 0 / 0 \\
ETH3D desk & Selected threshold & 2.852 & 7 / 8 & 8 & 0.195 & 4 / 69 \\
ETH3D desk & No repair & 0.993 & 2 / 9 & 7 & 5.068 & 121 / 1,128 \\
\bottomrule
\end{tabular}
\end{table*}

Repair uses NumPy on the ARM64 CPU of an NVIDIA GB10 workstation, not its GPU, with BLAS/OpenMP thread limits of one. Native lifecycle (memory-maintenance) times sum medians of five repeated component/event measurements with alternating method order. They include initialization, OBB/certificate construction, lazy population, selection, recalculation and score replay, excluding SLAM. Physical comparisons use the separate fixed-order protocol below.

\subsection{Replay Fidelity and Geometry Verification}
\label{sec:fidelity_eval}

Across 50,000 randomized trials, all 42,823 skipped contributions match full replay with zero numerical difference (exact floating-point equality, zero tolerance). Lazy/eager and single/cross-frame selection agree on this suite. Twenty-five-step revision chains reproduce 19,200 contributions and intermediate clipped scores, including saturation. Targeted cubic-support, fractional-border and large-depth-shift regressions all request recalculation, whereas deliberately weakened safeguards admit false skips. These tests complement the conditional guarantee rather than prove all floating-point paths.

Native evaluation records zero contribution differences across 16,729,036 comparisons in 120 configurations, 105 with revisions. TUM contributes 12,312,697 and default/adapted ETH3D 4,416,339. Counts include repeated regions and configurations. A separate eight-sequence audit checks 153,831 projected points over 96 frame pairs and 73 raw-data exports, rejecting reference interpolation gaps above 50 ms. Detailed fixtures, geometry controls and numerical conditions appear in the Supplement.

\subsection{Lifecycle Efficiency and Approximate Baselines}
\label{sec:efficiency_eval}

We compare optimized full replay, changed-pose replay and conservative frustum selection. The hindsight reference selects the fastest exact competitor separately for each configuration $s$,
\begin{equation}
t_{\mathrm{best}}(s)=\min\{t_{\mathrm{full}}(s),t_{\mathrm{changed}}(s),t_{\mathrm{frustum}}(s)\}.
\label{eq:best_exact_time}
\end{equation}
Aggregate ratios use summed times. This reference is not deployable. On dense TUM, summed complete repetition totals give reductions of 41.70--43.52\% against full replay and 35.68--37.97\% against repeat-specific hindsight. The six headline winners beat that reference in all five repetitions (Supplement S8.1).

On dense TUM ($g=4$), certification reduces lifecycle time by 42.17\% against full replay (140.96 to 81.52 s, 8/10 wins) and 36.22\% against hindsight (127.81 to 81.52 s, 6/10 wins), avoiding 73.38\% of evidence calls. The median per-configuration hindsight speedup is $1.05\times$. The largest replay workloads, StructureFar, SittingXYZ and Office, supply 46.18 of 46.29 s net savings. Three losses have only two revisions and roughly break even, consistent with limited setup amortization. Table~\ref{tab:dense_tum} covers all eleven suites. Adapted ETH3D soft wins 15/16 comparisons across four settings on four recordings, at $1.250$--$1.470\times$ aggregate speedup. ETH3D adapted hard ($g=1$) improves the aggregate but wins only 1/4.

Grid scale subdivides both image axes: $g=1,2,4$ yield 31--48, 123--192 and 465--733 accepted TUM regions. Sampling and filtering also change, so Figure~\ref{fig:complete_lifecycle} measures granularity rather than isolated region-count scaling. Room maps, which add regions from later keyframes as new space is observed, contain 188--240 regions. Unchanged-pose, frustum, coverage, subpixel and multiradius checks skip 12.6\%, 21.7\%, 1.9\%, 27.7\% and 9.5\% of dense evidence calls respectively. These are call shares, not runtime shares. Against full replay, aggregate TUM soft-scoring speedups rise from $1.40$ to $1.52$ to $1.73\times$ across these grid scales. Per-configuration results are in Supplement S8.1.

\noindent\textbf{Approximate repair.} Accumulated-motion thresholds measure change from each keyframe's last recalculated pose. The coupled settings in Figure~\ref{fig:runtime_fidelity} are distinct from the fixed-1-mm comparison at $0.05^\circ$, $0.10^\circ$, $0.25^\circ$ and $0.50^\circ$. Dense certification takes 81.52 s versus 85.45--88.39 s for those four settings, preserving replay outputs instead of producing 1,607--1,745 score and 6--10 class disagreements at revision events. Looser coupled 2.5/5 mm settings take 59.90/41.67 s with 11/70 class disagreements. On base maps all three coupled thresholds are faster (10.24--22.45 versus 26.25 s), with zero observed class disagreements but 101--180 score differences. Across all five paired aggregate repetitions for each 1 mm setting, certification reduces time by 4.47--8.58\%. These repeated measurements are descriptive, not a significance test. Class disagreements enter or leave uncertainty and are not verified physical errors.

\noindent\textbf{Ablation and memory.} Across 28 fixed-order conditions, disabling multiradius checks costs $2.39\times$ on dense StructureFar but $0.954\times$ on base SittingCurrent. Disabling Stages 3--4 costs $2.41\times$ on dense StructureFar. Eager construction costs $106$--$640\times$ in setup and $1.23$--$1.46\times$ overall. Fixed order and interacting stages limit causal attribution (Supplement S8.4).
Retained arrays use 368--372 bytes/pair in base/dense soft suites. For Office at $g=4$, certificate storage plus recorded per-certificate scratch peaks sums to 2,098.7 bytes/pair, not necessarily allocated simultaneously. Shared pyramids are separate. Office peak process memory rises from 1787.22 to 1939.16 MiB at base granularity and from 1888.85 to 2584.36 MiB at $g=4$ (Supplement S8.2).

\subsection{Physical Outcomes and Threshold Selection}
\label{sec:physical_eval}

Thresholds were selected on nine TUM development configurations excluding WalkingXYZ, minimizing replay discrepancies within certification's runtime budget. This selects $1\text{ mm}/0.05^\circ$ for base maps and $2.5\text{ mm}/0.125^\circ$ for dense maps. These settings were not retuned for the final implementation (Supplement S8.5). They offer no contribution-equality guarantee, whereas certification tests local invariance under its stated conditions.

WalkingXYZ uses 39 manual parent labels, while ETH3D \texttt{desk\_changing\_1} uses 25 reference-depth proxies with its reference frame selected after inspection. On dense maps each labeled region (parent) is split into subpatches (528/286), which are repaired separately and pooled back to the parent offline for scoring. A false removal labels a present/occluded region absent, excluding unobservable regions. A missed removal remains present/uncertain despite a removal label.

Certification matches full replay and the selected threshold's removal counts on both recordings (Table~\ref{tab:physical}). Threshold subpatch class disagreements are 0/3 and 4/69 final/accumulated, although pooled removal counts match. Physical benefits over no repair are mixed: WalkingXYZ reduces false/missed removals from 5/1 to 4/0, whereas ETH3D reduces missed removals (9 to 8) but increases false removals (2 to 7). Manually localized foreground regions detect all six removals without repair in a coarse-versus-localized region diagnostic (Supplement S8.7, Figure S2).

\noindent\textbf{Reference-pose agreement.} Against reference-pose scores on supported histories (measuring reference-geometry agreement, not physical labels), repair lowers mean RMSE in 5/6 TUM settings ($-0.003$ to $-0.042$; $+0.017$ on room soft) and 5/5 adapted ETH3D settings ($-0.052$ to $-0.195$), versus 0/5 on default ETH3D ($0$ to $+0.0034$, 1 tie; 1/4 recordings with revisions), while certification matches full replay exactly (Supplement Table~S13).

\section{Limitations, Future Work, and Conclusion}
\label{sec:conclusion}

\noindent\textbf{Limitations and future work.} Gains depend on scoring cost and depth structure. Base TUM hard scoring loses every hindsight comparison, and loose thresholds can preserve observed classes at lower cost. Lazy population inspects samples and increases memory. Cheaper rounded-projection and collision checks may reduce hard-mode overhead. These single-threaded NumPy results do not establish an advantage over optimized C++ or GPU replay.

Geometry and the initial map anchor remain fixed. Local keyframe anchors could support relative-pose bounds, but joint geometry and pose updates need new validation. Physical outcomes remain mixed, with ETH3D depth-proxy labels. Object-aligned regions~\cite{he2017mask,kirillov2019panoptic} and independent annotations could improve this evaluation. The guarantee remains conditional on bounds enclosing the implemented arithmetic.

\noindent\textbf{Conclusion.} Certified Evidence Reuse matches full replay in the recorded tests, reducing dense TUM lifecycle cost by 42.17\% against full replay and 36.22\% against hindsight. It also beats all four tested 1 mm thresholds in aggregate dense TUM runtime. Across four adapted ETH3D soft suites, it wins 15 of 16 comparisons against hindsight. Within these limits, local depth structure enables exact reuse.

\clearpage
\raggedbottom
\section*{LLM Usage Statement}
We used OpenAI tools to search for related work and debug code. We used ChatGPT to revise the manuscript’s text. We also obtained reviewer-style feedback on the manuscript from Anthropic Claude and Google Gemini. The authors take full responsibility for the methods, results, citations, conclusions, and final text.

{\small
\bibliographystyle{ieeenat_fullname}
\bibliography{main}

\begin{thebibliography}{32}
\providecommand{\natexlab}[1]{#1}
\providecommand{\url}[1]{\texttt{#1}}
\expandafter\ifx\csname urlstyle\endcsname\relax
  \providecommand{\doi}[1]{doi: #1}\else
  \providecommand{\doi}{doi: \begingroup \urlstyle{rm}\Url}\fi

\bibitem[Basch et~al.(1999)Basch, Guibas, and Hershberger]{basch1999data}
Julien Basch, Leonidas~J. Guibas, and John Hershberger.
\newblock Data structures for mobile data.
\newblock \emph{Journal of Algorithms}, 31\penalty0 (1):\penalty0 1--28, 1999.

\bibitem[Bescos et~al.(2018)Bescos, F{\'a}cil, Civera, and Neira]{bescos2018dynaslam}
Berta Bescos, Jos{\'e}~M. F{\'a}cil, Javier Civera, and Jos{\'e} Neira.
\newblock {DynaSLAM}: Tracking, mapping, and inpainting in dynamic scenes.
\newblock \emph{IEEE Robotics and Automation Letters}, 3\penalty0 (4), 2018.

\bibitem[Dai et~al.(2017)Dai, Nie{\ss}ner, Zollh{\"o}fer, Izadi, and Theobalt]{dai2017bundlefusion}
Angela Dai, Matthias Nie{\ss}ner, Michael Zollh{\"o}fer, Shahram Izadi, and Christian Theobalt.
\newblock {BundleFusion}: Real-time globally consistent {3D} reconstruction using on-the-fly surface reintegration.
\newblock \emph{ACM Transactions on Graphics}, 36\penalty0 (3):\penalty0 24:1--24:18, 2017.

\bibitem[Gottschalk et~al.(1996)Gottschalk, Lin, and Manocha]{gottschalk1996obbtree}
Stefan Gottschalk, Ming~C. Lin, and Dinesh Manocha.
\newblock {OBBTree}: A hierarchical structure for rapid interference detection.
\newblock In \emph{ACM SIGGRAPH}, pages 171--180, 1996.

\bibitem[Greene et~al.(1993)Greene, Kass, and Miller]{greene1993hierarchical}
Ned Greene, Michael Kass, and Gavin Miller.
\newblock Hierarchical {Z}-buffer visibility.
\newblock In \emph{ACM SIGGRAPH}, pages 231--238, 1993.

\bibitem[He et~al.(2017)He, Gkioxari, Doll{\'a}r, and Girshick]{he2017mask}
Kaiming He, Georgia Gkioxari, Piotr Doll{\'a}r, and Ross Girshick.
\newblock {Mask R-CNN}.
\newblock In \emph{IEEE International Conference on Computer Vision (ICCV)}, pages 2961--2969, 2017.

\bibitem[Hornung et~al.(2013)Hornung, Wurm, Bennewitz, Stachniss, and Burgard]{hornung2013octomap}
Armin Hornung, Kai~M. Wurm, Maren Bennewitz, Cyrill Stachniss, and Wolfram Burgard.
\newblock {OctoMap}: An efficient probabilistic {3D} mapping framework based on octrees.
\newblock \emph{Autonomous Robots}, 34:\penalty0 189--206, 2013.

\bibitem[K{\"a}hler et~al.(2016)K{\"a}hler, Prisacariu, and Murray]{kahler2016real}
Olaf K{\"a}hler, Victor~Adrian Prisacariu, and David~W. Murray.
\newblock Real-time large-scale dense {3D} reconstruction with loop closure.
\newblock In \emph{European Conference on Computer Vision (ECCV)}, pages 500--516, 2016.

\bibitem[Keetha et~al.(2024)Keetha, Karhade, Jatavallabhula, Yang, Scherer, Ramanan, and Luiten]{keetha2024splatam}
Nikhil Keetha, Jay Karhade, Krishna~Murthy Jatavallabhula, Gengshan Yang, Sebastian Scherer, Deva Ramanan, and Jonathon Luiten.
\newblock {SplaTAM}: Splat, track \& map {3D} {Gaussians} for dense {RGB-D SLAM}.
\newblock In \emph{IEEE/CVF Conference on Computer Vision and Pattern Recognition (CVPR)}, pages 21357--21366, 2024.

\bibitem[Kirillov et~al.(2019)Kirillov, He, Girshick, Rother, and Doll{\'a}r]{kirillov2019panoptic}
Alexander Kirillov, Kaiming He, Ross Girshick, Carsten Rother, and Piotr Doll{\'a}r.
\newblock Panoptic segmentation.
\newblock In \emph{IEEE/CVF Conference on Computer Vision and Pattern Recognition (CVPR)}, pages 9404--9413, 2019.

\bibitem[Labb{\'e} and Michaud(2019)]{labbe2019rtabmap}
Mathieu Labb{\'e} and Fran{\c{c}}ois Michaud.
\newblock {RTAB-Map} as an open-source lidar and visual simultaneous localization and mapping library for large-scale and long-term online operation.
\newblock \emph{Journal of Field Robotics}, 36\penalty0 (2):\penalty0 416--446, 2019.

\bibitem[Langer et~al.(2020)Langer, Patten, and Vincze]{langer2020robust}
Edith Langer, Timothy Patten, and Markus Vincze.
\newblock Robust and efficient object change detection by combining global semantic information and local geometric verification.
\newblock In \emph{IEEE/RSJ International Conference on Intelligent Robots and Systems (IROS)}, 2020.

\bibitem[Liso et~al.(2024)Liso, Sandstr{\"o}m, Yugay, Gool, and Oswald]{liso2024loopy}
Lorenzo Liso, Erik Sandstr{\"o}m, Vladimir Yugay, Luc~Van Gool, and Martin~R. Oswald.
\newblock {Loopy-SLAM}: Dense neural {SLAM} with loop closures.
\newblock In \emph{IEEE/CVF Conference on Computer Vision and Pattern Recognition (CVPR)}, pages 20363--20373, 2024.

\bibitem[Matsuki et~al.(2024)Matsuki, Murai, Kelly, and Davison]{matsuki2024gaussian}
Hidenobu Matsuki, Riku Murai, Paul H.~J. Kelly, and Andrew~J. Davison.
\newblock {Gaussian} {Splatting} {SLAM}.
\newblock In \emph{IEEE/CVF Conference on Computer Vision and Pattern Recognition (CVPR)}, pages 18039--18048, 2024.

\bibitem[Newcombe et~al.(2011)Newcombe, Izadi, Hilliges, Molyneaux, Kim, Davison, Kohli, Shotton, Hodges, and Fitzgibbon]{newcombe2011kinectfusion}
Richard~A. Newcombe, Shahram Izadi, Otmar Hilliges, David Molyneaux, David Kim, Andrew~J. Davison, Pushmeet Kohli, Jamie Shotton, Steve Hodges, and Andrew Fitzgibbon.
\newblock {KinectFusion}: Real-time dense surface mapping and tracking.
\newblock In \emph{IEEE International Symposium on Mixed and Augmented Reality (ISMAR)}, pages 127--136, 2011.

\bibitem[Newcombe et~al.(2015)Newcombe, Fox, and Seitz]{newcombe2015dynamicfusion}
Richard~A. Newcombe, Dieter Fox, and Steven~M. Seitz.
\newblock {DynamicFusion}: Reconstruction and tracking of non-rigid scenes in real-time.
\newblock In \emph{IEEE Conference on Computer Vision and Pattern Recognition (CVPR)}, pages 343--352, 2015.

\bibitem[Palazzolo et~al.(2019)Palazzolo, Behley, Lottes, Gigu{\`e}re, and Stachniss]{palazzolo2019refusion}
Emanuele Palazzolo, Jens Behley, Philipp Lottes, Philippe Gigu{\`e}re, and Cyrill Stachniss.
\newblock {ReFusion}: {3D} reconstruction in dynamic environments for {RGB-D} cameras exploiting residuals.
\newblock In \emph{IEEE/RSJ International Conference on Intelligent Robots and Systems (IROS)}, 2019.

\bibitem[Reijgwart et~al.(2020)Reijgwart, Millane, Oleynikova, Siegwart, Cadena, and Nieto]{reijgwart2019voxgraph}
Victor Reijgwart, Alexander Millane, Helen Oleynikova, Roland Siegwart, Cesar Cadena, and Juan Nieto.
\newblock {Voxgraph}: Globally consistent, volumetric mapping using signed distance function submaps.
\newblock \emph{IEEE Robotics and Automation Letters}, 5\penalty0 (1):\penalty0 227--234, 2020.

\bibitem[R{\"u}nz and Agapito(2017)]{runz2017cofusion}
Martin R{\"u}nz and Lourdes Agapito.
\newblock {Co-Fusion}: Real-time segmentation, tracking and fusion of multiple objects.
\newblock In \emph{IEEE International Conference on Robotics and Automation (ICRA)}, 2017.

\bibitem[Sandstr{\"o}m et~al.(2025)Sandstr{\"o}m, Zhang, Tateno, Oechsle, Niemeyer, Zhang, Patel, Gool, Oswald, and Tombari]{sandstrom2025splatslam}
Erik Sandstr{\"o}m, Ganlin Zhang, Keisuke Tateno, Michael Oechsle, Michael Niemeyer, Youmin Zhang, Manthan Patel, Luc~Van Gool, Martin Oswald, and Federico Tombari.
\newblock {Splat-SLAM}: Globally optimized {RGB}-only {SLAM} with {3D} {Gaussians}.
\newblock In \emph{IEEE/CVF Conference on Computer Vision and Pattern Recognition (CVPR) Workshops}, pages 1686--1697, 2025.

\bibitem[Schmid et~al.(2022)Schmid, Delmerico, Sch{\"o}nberger, Nieto, Pollefeys, Siegwart, and Cadena]{schmid2022panoptic}
Lukas Schmid, Jeffrey Delmerico, Johannes Sch{\"o}nberger, Juan Nieto, Marc Pollefeys, Roland Siegwart, and Cesar Cadena.
\newblock Panoptic multi-{TSDFs}: A flexible representation for online multi-resolution volumetric mapping and long-term dynamic scene consistency.
\newblock In \emph{IEEE International Conference on Robotics and Automation (ICRA)}, pages 8018--8024, 2022.

\bibitem[Schmid et~al.(2023)Schmid, Andersson, Sulser, Pfreundschuh, and Siegwart]{schmid2023dynablox}
Lukas Schmid, Olov Andersson, Aurelio Sulser, Patrick Pfreundschuh, and Roland Siegwart.
\newblock {Dynablox}: Real-time detection of diverse dynamic objects in complex environments.
\newblock \emph{IEEE Robotics and Automation Letters}, 8\penalty0 (10):\penalty0 6259--6266, 2023.

\bibitem[Schmid et~al.(2024)Schmid, Abate, Chang, and Carlone]{schmid2024khronos}
Lukas Schmid, Marcus Abate, Yun Chang, and Luca Carlone.
\newblock {Khronos}: A unified approach for spatio-temporal metric-semantic {SLAM} in dynamic environments.
\newblock In \emph{Robotics: Science and Systems (RSS)}, 2024.

\bibitem[Sch{\"o}ps et~al.(2019)Sch{\"o}ps, Sattler, and Pollefeys]{schops2019bad}
Thomas Sch{\"o}ps, Torsten Sattler, and Marc Pollefeys.
\newblock {BAD SLAM}: Bundle adjusted direct {RGB-D SLAM}.
\newblock In \emph{IEEE/CVF Conference on Computer Vision and Pattern Recognition (CVPR)}, pages 134--144, 2019.

\bibitem[Shewchuk(1997)]{shewchuk1997adaptive}
Jonathan~Richard Shewchuk.
\newblock Adaptive precision floating-point arithmetic and fast robust geometric predicates.
\newblock \emph{Discrete \& Computational Geometry}, 18\penalty0 (3):\penalty0 305--363, 1997.

\bibitem[Stier et~al.(2023)Stier, Angles, Yang, Yan, Colburn, and Chuang]{stier2023livepose}
Noah Stier, Baptiste Angles, Liang Yang, Yajie Yan, Alex Colburn, and Ming Chuang.
\newblock {LivePose}: Online {3D} reconstruction from monocular video with dynamic camera poses.
\newblock In \emph{IEEE/CVF International Conference on Computer Vision (ICCV)}, pages 7921--7930, 2023.

\bibitem[Sturm et~al.(2012)Sturm, Engelhard, Endres, Burgard, and Cremers]{sturm2012benchmark}
J{\"u}rgen Sturm, Nikolas Engelhard, Felix Endres, Wolfram Burgard, and Daniel Cremers.
\newblock A benchmark for the evaluation of {RGB-D SLAM} systems.
\newblock In \emph{IEEE/RSJ International Conference on Intelligent Robots and Systems (IROS)}, pages 573--580, 2012.

\bibitem[Sun et~al.(2021)Sun, Xie, Chen, Zhou, and Bao]{sun2021neuralrecon}
Jiaming Sun, Yiming Xie, Linghao Chen, Xiaowei Zhou, and Hujun Bao.
\newblock {NeuralRecon}: Real-time coherent {3D} reconstruction from monocular video.
\newblock In \emph{IEEE/CVF Conference on Computer Vision and Pattern Recognition (CVPR)}, pages 15598--15607, 2021.

\bibitem[Whelan et~al.(2015)Whelan, Leutenegger, Moreno, Glocker, and Davison]{whelan2015elasticfusion}
Thomas Whelan, Stefan Leutenegger, Renato~Salas Moreno, Ben Glocker, and Andrew Davison.
\newblock {ElasticFusion}: Dense {SLAM} without a pose graph.
\newblock In \emph{Robotics: Science and Systems (RSS)}, 2015.

\bibitem[Zhang et~al.(2023)Zhang, Tosi, Mattoccia, and Poggi]{zhang2023goslam}
Youmin Zhang, Fabio Tosi, Stefano Mattoccia, and Matteo Poggi.
\newblock {GO-SLAM}: Global optimization for consistent {3D} instant reconstruction.
\newblock In \emph{IEEE/CVF International Conference on Computer Vision (ICCV)}, pages 3727--3737, 2023.

\bibitem[Zhu et~al.(2025)Zhu, Li, Sandstr{\"o}m, Huang, Schindler, and Armeni]{zhu2025loopsplat}
Liyuan Zhu, Yue Li, Erik Sandstr{\"o}m, Shengyu Huang, Konrad Schindler, and Iro Armeni.
\newblock {LoopSplat}: Loop closure by registering {3D} {Gaussian} splats.
\newblock In \emph{International Conference on 3D Vision (3DV)}, 2025.

\bibitem[Zhu et~al.(2022)Zhu, Peng, Larsson, Xu, Bao, Cui, Oswald, and Pollefeys]{zhu2022niceslam}
Zihan Zhu, Songyou Peng, Viktor Larsson, Weiwei Xu, Hujun Bao, Zhaopeng Cui, Martin~R. Oswald, and Marc Pollefeys.
\newblock {NICE-SLAM}: Neural implicit scalable encoding for {SLAM}.
\newblock In \emph{IEEE/CVF Conference on Computer Vision and Pattern Recognition (CVPR)}, pages 12786--12796, 2022.

\end{thebibliography}
}
\onecolumn
\newcount\supppage \supppage=1
\loop
  \edef\suppship{\noexpand\AtBeginShipoutNext{\noexpand\AtBeginShipoutUpperLeft{\noexpand\put(0,-\noexpand\paperheight){\noexpand\includegraphics[page=\the\supppage,width=\noexpand\paperwidth,height=\noexpand\paperheight]{supplement.pdf}}}}}%
  \suppship\thispagestyle{empty}\mbox{}\newpage
  \advance\supppage by 1
\ifnum\supppage<26 \repeat
\end{document}